%% file: main.tex
\documentclass{article}

\usepackage{microtype}
\usepackage{graphicx}
\usepackage{subcaption}
\usepackage{booktabs}
\usepackage{multirow}
\usepackage{array}
\usepackage{xcolor}
\usepackage{colortbl}
\usepackage{tabularx}
\usepackage{float}
\definecolor{oursbg}{HTML}{E6F4F6}
\definecolor{refbg}{HTML}{F6F7F9}
\usepackage[hyperfootnotes=false]{hyperref}

\usepackage[preprint]{icml2026}

\usepackage{iftex}
\ifXeTeX
  \usepackage{fontspec}
\fi

\usepackage{amsmath}
\usepackage{amssymb}
\usepackage{mathtools}
\usepackage[capitalize,noabbrev]{cleveref}
\usepackage{xurl}
\usepackage{enumitem}

\newcommand{\method}{MappedAttention}
\newcommand{\x}{\ensuremath{\times}}
\newcommand{\sig}{\ensuremath{^{*}}}
\newcommand{\dg}{\ensuremath{^{\dagger}}}

\icmltitlerunning{MappedAttention: Grouping Similar Keys into Virtual Pages for Sparse Attention}

\begin{document}
\raggedbottom
\widowpenalty=10000
\clubpenalty=10000

\twocolumn[
  \icmltitle{MappedAttention: Grouping Similar Keys into Virtual Pages\texorpdfstring{\\}{ }for Sparse Attention}

  \begin{icmlauthorlist}
    \icmlauthor{Xiangzhong Ye}{}\quad
    \icmlauthor{Qiuzhen Lin}{}\quad
    \icmlauthor{Xiangtao Li}{}\quad
    \icmlauthor{Ka-Chun Wong}{}
  \end{icmlauthorlist}
  \icmlkeywords{Sparse attention, long-context LLMs, KV cache, router, quantization}

  \vskip 0.16in
  {\begin{center}
    \includegraphics[width=\textwidth]{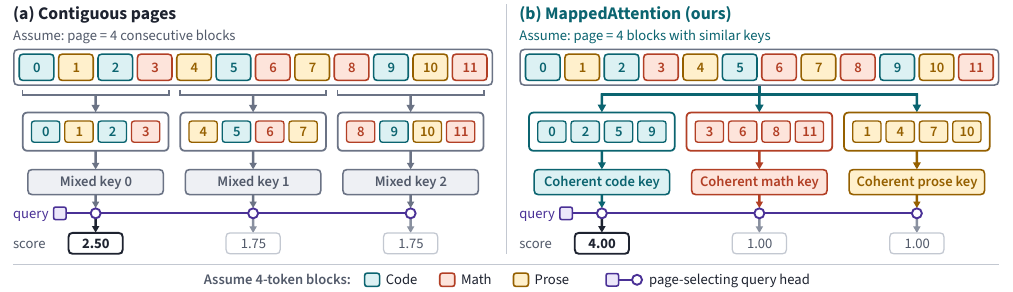}
    \captionof{figure}{(Illustrative Example) Assuming 4-token blocks for illustration (earlier NSA uses 32- or 64-token blocks, while recent routers such as Qwen4 use 4-token blocks), we show twelve blocks under two page layouts, each scanning three page keys instead of twelve block keys. (a)~Contiguous pages assume four consecutive blocks per page and mix content in every page key. (b)~\method{} groups four blocks with similar keys into each virtual page and leaves the KV cache in place. Assuming a page-selecting query head scores code blocks 4 and others 1, the best contiguous page scores 2.50 whereas the coherent code virtual page scores 4.00.}
    \label{fig:teaser}
  \end{center}}
  \vskip 0.10in
]

\printAffiliationsAndNotice{}

\input{sec/abstract}
\input{sec/intro}
\input{sec/method}
\input{sec/experiments}
\input{sec/related}
\input{sec/conclusion}

\section*{Impact Statement}
\method{} reduces the memory-bandwidth and compute overhead of long-context LLM inference without modifying pretrained model weights or altering the underlying KV cache. Lowering router traffic and decode latency decreases the GPU energy and hardware cost required to serve million-token reasoning and code-understanding workloads. Because the method operates purely as an inference-time routing mechanism over existing models, it introduces no additional data-collection or safety risks beyond those of the base language models.

\bibliography{refs}
\bibliographystyle{icml2026}

\newpage
\appendix
\onecolumn
\input{sec/appendix}

\end{document}

%% file: sec/abstract.tex
\begin{abstract}
Native sparse attention cuts attention cost by grouping tokens into pages, scoring one router key per page and attending only to the top pages. Each router has to scan every key at each decode step; for example, at one million tokens, the routers occupy 32.3\% of each Qwen4-35B-A3B decode step at the batch size of 32. Enlarging contiguous pages can accelerate the scan but mixes unrelated neighboring tokens and dilutes page context. We present \method{}, a training-free router that enlarges pages with coherent page keys while retaining performance across multiple models on different tasks. Specifically, we propose a causal online rule to group similar blocks into virtual pages based on key similarity and rotary span with a local adjacency bonus without moving the KV cache. Split-plane NVFP4 page keys with a split refresh cadence further cut router key reads by 12.64\x{}. At one million tokens, the in-model router runs 7.88\x{} faster and the decode step runs 1.39\x{} faster than its original instance. Qwen4 averages 77.6\% over five reasoning, long-code and retrieval tasks, against 76.3\% with its original router and 75.8\% with enlarged contiguous pages. Without any calibration, \method{} can be generalized to DeepSeek-V4-Flash and GLM-5.3-Flash and sparsifies the full-attention layers of three hybrid models.
\end{abstract}

%% file: sec/intro.tex
\section{Introduction}
\label{sec:intro}

Native sparse attention makes the router the growing cost of long-context decoding. Recent open models pair each sparse attention layer with a lightweight router that scores one compressed key per small block of the KV cache~\citep{yuan2025nsa,deepseek2025v32,qwen2026qwen4}. Attention then reads only the top-scoring blocks within a fixed token budget, and its cost stays flat as the context grows. The router, however, still scans every block key at every decode step, and a smaller budget does not help because the router must score all blocks to find the best ones. On Qwen4-35B-A3B with 32 requests in a batch, the router's share of the decode step grows from 5.9\% at 128K tokens to 32.3\% at one million tokens (\cref{fig:scaling}a).

Coarser contiguous pages shrink the scan but blur what the router sees. The direct remedy averages the keys of four neighboring blocks into one page key and scans a quarter as many keys. A query's score for a page is then the average of its scores for the member blocks, and the page scores high only when all four members are relevant. Consider a question about a function defined early in a 128K-token repository. A fixed 16-token boundary can place the 4-token block that holds the definition on one page with three blocks of unrelated boilerplate, and the page mean then averages them and can fall below the selection cutoff. The blocks a query needs are often far apart in the cache, and adjacent blocks are often unrelated. Physical contiguity is not co-activation. \Cref{fig:teaser} shows the effect on twelve blocks of code, math and prose: every contiguous page key mixes several kinds, and the best page for a code query holds only two of the four code blocks. The loss is measurable on real models, where contiguous 16-token pages cost DeepSeek-V4-Flash 8.8 points on RULER at 32K and 64K and lower Qwen4's average over RULER and LongBench-4 by 2.6 points.

A better grouping has to meet three requirements. It cannot move KV data, because serving engines share cached prefixes across requests and attention kernels read the cache in place. It must be causal, because a prefill query may only see pages built from blocks before it. It should need no training, because native routers are trained together with the model and a new page layout should not require retraining them.

\method{} meets all three by grouping blocks by what their keys say rather than where they sit. It keeps the router's scoring function and selection budget and changes only which blocks share a page key. Each new block joins one of at most 64 open virtual pages when its centered key matches the page. The rule adds a small bonus for staying on the previous block's page and a cost for pages whose members spread across a long rotary span. A virtual page stores one mean key and pointers to at most four blocks, and attention follows the pointers back to the original tokens while the KV cache never moves. On real documents 96\% of virtual pages fill all four slots, and 46\% of the pages with several blocks join blocks that are not adjacent.

Grouped page keys also survive aggressive compression. We store each page key in 4-bit NVFP4 and split it into two planes, and the 64 position-free dimensions are scored at every decode step. The 48 slowly rotating dimensions change little from step to step, and we refresh their scores every eighth step. Together these choices read 12.64\x{} fewer router key bytes than the original block keys. In vLLM at one million tokens and batch 32, the Qwen4-35B-A3B router runs 7.88\x{} faster and the whole decode step 1.39\x{} faster, with no change to any model weight.

Our contributions are as follows:
\begin{itemize}[leftmargin=1.2em,itemsep=1pt,topsep=2pt]
\item A causal online grouping rule that turns block routing into virtual-page routing without moving the KV cache, in which each prefill query sees the pages as they stood at its own position. A page-size term extends the rule to layers with full attention.
\item Split-plane and split-cadence NVFP4 page keys that read 12.64\x{} fewer router key bytes. With them the in-model router of Qwen4-35B-A3B runs 7.88\x{} faster at one million tokens, and the model averages 77.6\% over five reasoning, long-code and retrieval tasks, against 76.3\% with the original router and 75.8\% with contiguous pages.
\item Transfer without calibration to two other native sparse routers and to three hybrid models with full-attention layers. Gains over contiguous pages reach 6.2 points on RULER with DeepSeek-V4-Flash and 9.6 points on 64K RULER with Kimi-Linear.
\end{itemize}

%% file: sec/method.tex
\section{MappedAttention}
\label{sec:method}

\method{} keeps the router of each sparse layer and replaces its fixed block-to-page map with one built online from the keys. This section first explains why page means dilute, then defines the admission rule and compresses the page keys.

\subsection{Block routing and mean-key dilution}
\label{sec:setup}

A block router scores one key per block and hands the best blocks to attention. We split the context into blocks of four tokens indexed by $b$ (matching the 4-token router blocks of Qwen4, DeepSeek-V4 and GLM-5.3, whereas earlier NSA~\citep{yuan2025nsa} used 32- or 64-token blocks), and each sparse layer stores one router key $k_b\in\mathbb{R}^{d}$ per block, separate from the attention keys. At decode step $t$ the router forms $H$ query heads $q_{t,h}$ and scores block $b$ by
\begin{equation}
  s_t(b)=\sum_{h=1}^{H} w_{t,h}\,\mathrm{ReLU}\!\left(q_{t,h}^{\top}k_b\right),
  \label{eq:route}
\end{equation}
where the head weights $w_{t,h}$ are constant on Qwen4 ($H=4$, $w_{t,h}=1/\sqrt{128}$) and computed from the query on DeepSeek-V4 and GLM-5.3. Attention then reads the full keys and values of the top blocks within a token budget, which on Qwen4 holds 2,048 tokens: 4 sink blocks, the 64 most recent blocks and 444 remote blocks chosen by the router~\citep{xiao2024streamingllm}. Selection is cheap per block, but the router scans every block key at every step.

A page key averages its members, and averaging dilutes any member that disagrees with the rest. A page $p$ holds up to four blocks and stores the mean key $\bar k_p=\frac{1}{|p|}\sum_{b\in p}k_b$, and scoring $\bar k_p$ in place of $k_b$ in \cref{eq:route} scans a quarter as many keys. For each head, $q^{\top}\bar k_p$ equals the mean of the members' dot products, and one relevant block among three unrelated ones therefore keeps only about a quarter of its lead. If the page is still selected, its three unrelated blocks also take up attention budget. Contiguous paging fixes membership by position, while \method{} chooses membership from the keys.

Routers apply rotary position embeddings (RoPE)~\citep{su2021roformer} to only part of each key. We write $k_b=[k_b^{R};k_b^{N}]$, where the rotary part $k_b^{R}$ has $d_R$ dimensions and the position-free (NoPE) part $k_b^{N}$ has $d_N$, with $d_R=d_N=64$ on Qwen4 and DeepSeek-V4 and $d_R=0$, $d_N=128$ on GLM-5.3. The NoPE part describes content regardless of position, and the admission rule compares blocks by it.

\subsection{Causal online admission}
\label{sec:admission}

Each block is placed once, when it becomes eligible for remote selection, by comparing its NoPE key with the open pages. Raw keys share a large common component that makes unrelated blocks look alike, and we therefore remove a running mean and normalize:
\[
  z_b=\frac{A\,(k_b^{N}-m_b)}{\big\|A\,(k_b^{N}-m_b)\big\|},\qquad
  m_b=\frac{n_0\,\mu_0+\sum_{i<b}k_i^{N}}{n_0+b},
\]
where $\mu_0$ is a prior mean with weight $n_0$ and $A$ is a fixed linear map. Each open page $w$ keeps $c_w$, the normalized sum of its members' vectors $z$, and block $b$ scores it by
\begin{equation}
  \begin{split}
  u(b,w)={}&z_b^{\top}c_w+\gamma\,\mathbf{1}[w=w_{b-1}]\\
           &-\alpha\,\ln(1+\Delta_w/2)\,/\ln\theta,
  \end{split}
  \label{eq:admit}
\end{equation}
where $w_{b-1}$ is the page of the previous block, $\Delta_w$ is the distance in tokens from the first block of $w$ to block $b$ and $\theta$ is the RoPE base.

Each term of \cref{eq:admit} protects the page mean. Similarity groups blocks that agree, and the continuity bonus $\gamma$ keeps a phrase or a line of code together when its next block matches another page about as well. The span cost limits rotary cancellation: RoPE frequencies are spaced geometrically between 1 and $1/\theta$, and members $\Delta$ tokens apart fall out of phase on roughly a fraction $\ln\Delta/\ln\theta$ of the rotary dimensions, which then cancel in the mean key. We use $\gamma=0.15$ and $\alpha=0.5$ on every model, with $\alpha=0$ when $d_R=0$.

In a small example, similarity and continuity send block $b_6$ to page A. The block arrives while pages A $=\{b_0,b_3,b_5\}$ and B $=\{b_1,b_2,b_4\}$ are open. With $\theta=10^7$ as on Qwen4, its distances of 24 and 20 tokens to the first blocks of A and B cost 0.08 and 0.07. Page A also holds the previous block $b_5$ and earns the continuity bonus. Similarities of 0.66 and 0.30 then give scores of 0.73 and 0.23, and $b_6$ joins A, the only page above the threshold of 0.55.

A block joins its best page when $u\ge\tau$ and otherwise opens a new page, and a page seals at four blocks and frees its slot. At most $W=64$ pages are open at once, and when all of them are open the threshold drops to $\tau_{\rm low}$. If no page clears it, the least recently updated page is evicted and its blocks fill sequential overflow pages. For $d_N=64$ we use $(\tau,\tau_{\rm low})=(0.55,0.30)$ and scale both by $\sqrt{64/d_N}$ for other widths. The cosine between random unit vectors shrinks as $1/\sqrt{d_N}$, and with this scaling the average page holds 15.4 to 16.0 tokens on every model, at widths from 64 to 576. Each admission costs $O(Wd_N)$ operations, independent of the context length.

Pages change while a prompt is processed, and each prefill query must see them as they stood at its own position. Selecting with the final pages and masking future blocks afterwards is too late. By then a future block has already moved the mean key of the page it joined, and with it the rank of that page. We therefore store every change as a new page version with a validity interval, and each prefill query scores the versions valid at its position. During decoding the page table is updated in place as blocks become eligible.

Full-attention layers have no router, and we score pages with the layer's own keys. A block key averages the attention keys of its four tokens, and page keys average block keys as before. A head with query $q$ and width $d_h$ gives page $p$ the logit
\begin{equation}
  \ell(p)=q^{\top}\bar k_p/\sqrt{d_h}+\ln n_p,
  \label{eq:full}
\end{equation}
where $n_p$ counts the tokens on the page. If every token on the page had logit $a$, together they would add $n_p e^{a}$ to the softmax denominator, which is exactly what a single logit $a+\ln n_p$ adds. Heads that share a KV head average their softmax probabilities over pages to rank them, and attention then runs exactly over the selected tokens.

No weights change in any experiment, and only Qwen4 uses calibration statistics, which we compute once by forward passes over unlabeled text. The prior mean $\mu_0$ averages NoPE keys over FineWeb-Edu~\citep{penedo2024fineweb}, code and math with weights 0.4, 0.3 and 0.3, and $n_0=16$. The map $A$ mixes the identity with the normalized square root of the router-query second moment over 72 FineWeb-Edu documents, which up-weights directions in which a difference between keys changes query scores (\cref{app:settings}). The other six models run without calibration, with $\mu_0=0$, $A=I$ and $n_0=16$, or $n_0=4$ on Qwen3.5, and \cref{sec:ablations} confirms that Qwen4 also beats matched-byte contiguous pages significantly with $\mu_0=0$ and $A=I$.

\subsection{Split-plane and split-cadence page keys}
\label{sec:bytes}

\begin{figure}[t]
  \centering
  \includegraphics[width=\columnwidth]{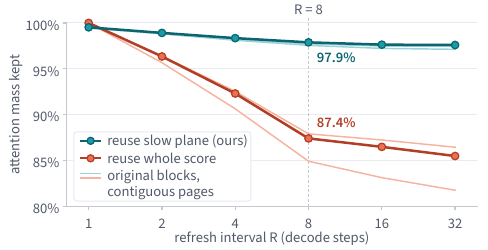}
  \caption{Attention mass kept by the selection when page scores are refreshed only every $R$ decode steps on Qwen4-35B-A3B, relative to fresh scores at every step. Thick curves show \method{} with slow-plane reuse (NVFP4-112d keys) and with whole-score reuse; faint curves show original 4-token blocks and contiguous pages under the same two schemes.}
  \label{fig:reuse}
\end{figure}

Compressing each page key multiplies the saving from grouping. The Qwen4 router stores a 128-dimensional FP8 key for every block, or 512\,B per 16 tokens. We store page keys in NVFP4, which packs 4-bit E2M1 values with one FP8 E4M3 scale per 16 values, and we also split the rotary part by frequency. The 16 fastest rotary dimensions lose their alignment within a few decode steps: on Qwen4 their query autocorrelation across 8 steps is 0.37, against 0.69 for the other 48 rotary dimensions and 0.66 for the NoPE part. On DeepSeek-V4-Flash, whose router has the same split, they carry only 0.9\% of the key energy, and we drop them. The remaining two planes store 64 NoPE dimensions in 36\,B and 48 slow rotary dimensions in 27\,B, and a page key of 63\,B takes 8.13\x{} fewer bytes than the four block keys it replaces.

The two planes contribute separate dot products to each head's score, and they change at different rates. The NoPE plane follows the content of the current query and is scored at every step. Scores on the slow rotary plane barely move between steps, and we cache them per head in FP16 and refresh them every $R$ steps. With $R=8$ the 27\,B plane is read once in eight steps, a page that gains a block is rescored at once, and prefill scores both planes exactly. On Qwen4 this reuse retains 97.9\% of the attention mass that fresh scores select, against 87.4\% when whole scores are reused (\cref{fig:reuse}, \cref{app:reuse}).

Averaged over eight steps a page key reads 39.4\,B, where the original router reads 512\,B for the same 16 tokens. Rounding this read up to 40\,B per page at a measured fill of 15.8 tokens per page gives the 12.64\x{} we quote. Exact accounting gives 13.00\x{} at full pages and 10.81\x{} when the 8\,B score cache read is also counted (\cref{app:bytes}). The KV cache keeps its layout and precision throughout, and $R=1$ at 8.13\x{} and $R=8$ at 12.64\x{} serve as two operating points that trade key bytes for accuracy (\cref{sec:ablations}).

%% file: sec/experiments.tex
\section{Experiments}
\label{sec:experiments}

\input{tables/tab_qwen4_zero_train}

Every experiment runs seven models with their weights unchanged. Qwen4-35B-A3B~\citep{qwen2026qwen4} carries most of the study, and its 10 sparse layers sit among 30 Gated DeltaNet layers~\citep{yang2025gateddeltanet}. On AIME 24+25, MATH-500 level~5~\citep{hendrycks2021math} and LiveCodeBench v6~\citep{jain2024livecodebench} it decodes greedily in thinking mode with up to 12,288 new tokens, from prompts of at most 1,716 tokens. LongBench v2 Code~\citep{bai2024longbenchv2} instead places 128K tokens of code in the prompt. RULER~\citep{hsieh2024ruler} covers 13 tasks with 65 examples at each of 32K and 64K tokens, and LongBench-4 averages HotpotQA, 2WikiMQA, MuSiQue and RepoBench-P~\citep{liu2024repobench} from LongBench~\citep{bai2024longbench} with 25 examples each. Asterisks mark paired bootstrap 95\% intervals against contiguous pages that exclude zero, daggers mark means whose interval against the Original lies below zero, and \cref{app:settings} lists the settings of every model.

\subsection{Million-token decoding on Qwen4}
\label{sec:qwen4}

\begin{figure}[t]
  \centering
  \includegraphics[width=\columnwidth]{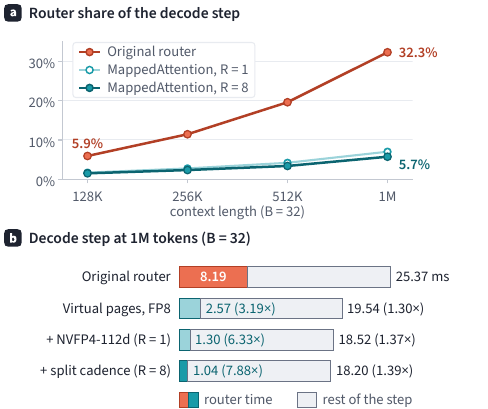}
  \caption{Router cost of Qwen4-35B-A3B inside the full 40-layer decode step in vLLM, at batch 32 on one RTX PRO 6000. (a)~Share of the step spent in the 10 sparse-layer routers. (b)~Router time and the rest of the step at one million tokens, with speedups over the Original router in parentheses.}
  \label{fig:scaling}
\end{figure}

\method{} removes most of the router cost at one million tokens. We time the whole 40-layer decode step in vLLM~\citep{kwon2023vllm} with CUDA graphs on one RTX PRO 6000, for 32 requests that share a prefix. The Original router's share of the step grows from 5.9\% at 128K tokens to 32.3\% at 1M (\cref{fig:scaling}a). At 1M, virtual pages with FP8 keys cut the time of the 10 routers from 8.19 to 2.57\,ms, a 3.19\x{} speedup (\cref{fig:scaling}b). NVFP4-112d keys bring it to 1.30\,ms and the split cadence to 1.04\,ms, or 7.88\x{} faster and 5.7\% of the step. The step falls from 25.37 to 18.20\,ms, 1.39\x{} faster, and decoding throughput rises from 1,261 to 1,758 tokens per second. Removing the router entirely would bound the step speedup at 1.48\x{}, and at 512K tokens the step is already 1.16\x{} faster. Admission itself adds little work: building the page table of a one-million-token sequence takes 6.5\,ms across the 10 layers.

The step saving equals the router saving, because the rest of the step does not change. Outside the routers, the 1M-token step takes 17.16\,ms with the split cadence and 17.18\,ms with the Original router, and following block pointers therefore adds no measurable attention time. Within the split cadence, a refresh step takes 18.68\,ms and a reuse step 18.14\,ms, and their 1:7 mix gives the 18.20\,ms average. Real pages average 15.68 tokens rather than 16, which adds 0.69\% to the step relative to full pages (\cref{app:timing}). The speedup does not rely on prefix sharing: across 32 requests with separate key buffers and page tables, the 10 routers still run 7.75\x{} faster at 1M tokens (8.14 to 1.05\,ms, shrinking the key working set from 10.74 to 1.35\,GB), and forking the 64 open pages across 10 layers for 32 branched requests takes 13.3\,\textmu{}s (585\,KiB per request). During chunked prefill (8,192-token chunks), recycling transitional page versions per chunk caps version-table memory at 3.37\,MiB across all 10 layers (0.11\% of the 512K KV cache), leaves 28.5\,MiB of final page tables at 512K against 160\,MiB for the Original, and runs 3.7\% faster in time to first token at 512K (23.88 vs.\ 24.80\,s; 1.30\x{} faster on the 10-layer prefill router at 1M).

The compressed router preserves Qwen4's accuracy across reasoning, long-code and retrieval tasks (\cref{tab:qwen4}). With FP32 page keys, \method{} averages 77.6\% against 76.3\% for the Original and 75.8\% for contiguous pages. It gains 5.0 points on AIME and 3.3 on LiveCodeBench, and it holds LongBench v2 Code at 54.0 where contiguous pages drop to 50.0. The NVFP4-112d keys with $R=8$ read 12.64\x{} fewer router key bytes and also reach 77.6\%, with gains of 3.3 points on both AIME and LiveCodeBench. They score 96.9 on RULER, above the Original at 96.2 and contiguous pages at 94.8, while MATH-500 level~5 stays between 89.6 and 90.3 in every row. \Cref{app:repobench} reports 128K RepoBench-P, a single-line completion task on which contiguous pages hold up better.

On the reasoning tasks the router works on generated text. Their prompts fit within the budget of 2,048 tokens, and the router starts to select only once the reasoning trace outgrows it. Most pages it scores therefore hold tokens that the model itself wrote, and grouping thus works on generated traces as well as on the 128K-token prompts of the two code tasks.

\subsection{Native sparse routers}
\label{sec:native}

\input{tables/tab_cross_native}

The admission rule transfers to other native sparse routers without calibration (\cref{tab:native}). DeepSeek-V4-Flash~\citep{deepseek2026v4}, pruned to 150B parameters, has 21 sparse layers whose 64-head router scores 128-dimensional FP4 keys with $d_R=d_N=64$. GLM-5.3-Flash~\citep{zai2026glm53} has 11 sparse layers whose 32-head router uses 128 NoPE dimensions and no rotary part, which turns the span cost off. Both routers natively score 4-token units, which we group into 16-token pages under each router's budget of 2,048 tokens. We reuse the Qwen4 hyperparameters with thresholds scaled to $d_N$, $\mu_0=0$ and $A=I$.

On DeepSeek-V4-Flash, contiguous pages lose 8.8 points of RULER, and \method{} recovers 6.2 of them with an interval above zero. Retrieval accounts for the gain: on the eight needle tasks at 32K virtual pages score 96.3 against 82.5 for contiguous pages, and at 64K \method{} reaches 96.8 against 92.0 (\cref{app:deepseek}). It also edges contiguous pages on LongBench-4, 58.1 against 57.7, and ties the Original on LongBench v2 Code at 38.0. Contiguous pages fall 4.3 points below the Original on the three-suite mean, with an interval below zero, whereas \method{} stays within 1.4 points at 63.7. Over eight benchmarks that add three reasoning tasks and 128K RepoBench-P, its mean of 70.7 lies between contiguous pages at 69.2 and the Original at 71.6. The selected blocks also keep 90.0\% of the attention mass that the Original router's blocks capture, against 85.9\% for contiguous pages. On language modeling at 16K tokens, virtual pages lower perplexity relative to contiguous pages in all four domains, from 9.995 to 9.932 on average, against 9.875 for the Original.

On GLM-5.3-Flash \method{} reaches the highest mean, 74.1 against 72.2 for contiguous pages and 73.5 for the Original, at a measured key reduction of 3.98\x{}. Both layouts tie on RULER at 97.3, 1.2 points below the Original, and LongBench-4 stays between 60.1 and 61.1 for all three routers. The difference comes from LongBench v2 Code with thinking enabled, where \method{} scores 64.0 against 58.0 for contiguous pages and 62.0 for the Original (\cref{app:glm}).

MiniMax-M3.1-Flash~\citep{minimax2026m31,lai2026msa2} marks the edge of this transfer. All 60 of its layers are sparse with no dense layer to back up a missed block, and its router scores single tokens and ranks 128-token blocks by their best token. Virtual 16-token pages tie contiguous ones on 32K RULER at 98.5 but trail them on 128K RepoBench-P, 40.4 against 46.1 (\cref{app:minimax}).

\subsection{Full-attention models}
\label{sec:full}

\input{tables/tab_four_family_adapt}

Virtual pages also make the full-attention layers of hybrid models sparse without training (\cref{tab:dense}). In three such models we make only the full-attention layers sparse and keep all other layers unchanged. Nemotron-3.5-Lightning-30B-A3B~\citep{nvidia2026nemotron35} has 6 GQA layers among Mamba-2 layers, Qwen3.5-9B~\citep{qwen2026qwen35} has 8 GQA layers among Gated DeltaNet layers, and Kimi-Linear-48B-A3B~\citep{moonshot2025kimilinear} has 7 MLA layers among linear-attention layers. Because each Kimi-Linear head maps a shared 576-dimensional latent to its key with a linear map, the mean latent yields every head's mean key exactly, and one latent mean per page serves all heads. Each sparse layer keeps sink and local tokens (64 and 1,024 on Qwen3.5, 16 and 256 elsewhere) and selects 1,024 remote tokens by \cref{eq:full}.

Long-range retrieval gains the most from virtual pages. On 64K RULER \method{} beats contiguous pages by 8.2 points on Nemotron, 6.4 on Qwen3.5 and 9.6 on Kimi-Linear, all with intervals above zero. On Kimi-Linear it even exceeds full attention, 87.7 against 86.7. At 32K it gains 6.7 points on Qwen3.5 and 1.3 on Kimi-Linear and stays within 0.8 on Nemotron. LongBench-4 moves less, with Qwen3.5 and Kimi-Linear within 0.5 points of contiguous pages while Nemotron loses 5.3 points. The three-suite mean rises on all three models, by 0.7, 4.2 and 3.6 points on Nemotron, Qwen3.5 and Kimi-Linear. The LongBench-4 drop on Nemotron lines up with its key layout: its attention keys have no rotary part, which turns the span cost off and lets its pages join blocks that lie far apart, favoring needle retrieval at 64K over multi-document questions. Against Quest~\citep{tang2024quest}, which keeps per-dimension bounds for each page and stores twice as much page metadata, \method{} raises the three-suite mean by 7.5 points on Nemotron, 14.9 on Qwen3.5 and 9.7 on Kimi-Linear (\cref{tab:dense}).

Grouping also cuts the memory and time of sparse decoding. At 128K tokens and batch 16, the eight sparse layers of Qwen3.5-9B with 4-token blocks and a 256-token remote budget hold 8,124\,MiB of block keys and spend 7.36\,ms on routing and attention. Virtual pages with a four times larger budget of 1,024 tokens hold 2,101\,MiB (3.87\x{} less) and take 3.28\,ms (2.24\x{} faster), while full attention takes 47.07\,ms.

\subsection{Ablations and page dynamics}
\label{sec:ablations}

\input{tables/tab_ablations}

At equal key bytes, virtual pages beat contiguous pages on every suite (\cref{tab:ablation}). With NVFP4-112d keys scored at every step ($R=1$), both layouts read 8.13\x{} fewer key bytes, and \method{} averages 85.2 against 81.6, a gain of 3.6 points with an interval above zero. It stays within 0.3 points of the Original, while every contiguous layout of 16 or more tokens falls significantly below it. With the split cadence ($R=8$) both layouts read 12.64\x{} fewer bytes, and \method{} leads 84.1 to 82.1 on the mean and wins all three suites. Compressing keys from FP32 to NVFP4-112d costs contiguous pages 1.3 points but raises virtual pages from 83.7 to 85.2, and moving from $R=1$ to $R=8$ trades 1.1 points for 1.60\x{} fewer key bytes per page (\cref{app:bytes}). Factorizing this gain (\cref{app:ablations}) shows that 4-bit block-16 NVFP4 alone lifts 32K RULER by 4.4 points ($[+0.4,+9.4]$) and interacts by $+6.3$ points on LongBench-4 ($[+1.1,+11.9]$) with dropping the 16 fast rotary dimensions, as block-scaled quantization zeroes small background fluctuations before $\mathrm{ReLU}$ on coherent virtual pages while eroding diluted contiguous means. Applying the same NVFP4-112d keys at $R=8$ to the Original 4-token blocks (83.4 mean, 3.46\,ms 1M router) or contiguous 8-token pages (84.0, 1.79\,ms, 5.40\x{} total reads) trails 16-token \method{} at $R=1$ on every suite as well as in speed and traffic (85.2, 1.34\,ms, 7.96\x{} in the same multi-granularity kernel), while $R=8$ cuts router time further to 1.09\,ms. LongBench-4 separates the layouts most: every 16-token layout trails the Original's 64.2, and HotpotQA accounts for most of that gap (\cref{app:ablations}).

Grouping matters more as pages grow. With FP32 keys, contiguous pages fall from 85.5 with the Original 4-token blocks to 84.9 at 8 tokens, 82.9 at 16 and 82.5 at 32. Virtual pages trail contiguous ones by 0.6 points at 8 tokens but lead by 0.8 at 16 and by 3.0 at 32. At 32 tokens they gain 5.1 points on 32K RULER with an interval above zero and match the Original's 85.5 while scanning 7.66\x{} fewer keys. The 32-token pages gain mostly on multi-hop questions, where HotpotQA and 2WikiMQA reach 74.4 and 66.7 against 67.8 and 58.8 for contiguous 32-token pages. They give ground where finer pages matter. On 64K RULER they score 95.8 against 98.5 for 16-token pages with NVFP4-112d keys, and on the RepoBench-P task of LongBench-4 they fall to 46.2 against 49.8 at 16 tokens. On LongBench-4 their pages also fill only 91.8\% of their slots, against 96.1\% at 16 tokens. Sixteen-token pages with NVFP4-112d keys therefore remain the operating point, at 85.2 with 8.13\x{} and 84.1 with 12.64\x{} fewer key bytes.

Each admission term protects accuracy on LongBench-4. Removing the mean removal, the span cost or the continuity bonus lowers it from 62.4 to between 59.5 and 60.1, while RULER moves the other way by at most 4.7 points at 32K (\cref{tab:app_sweep}). The rule also tolerates changes to its two main settings. Stricter thresholds of $(0.75,0.50)$ raise the three-suite average to 85.1, 2.2 points above contiguous pages with an interval that excludes zero. Looser thresholds or 16 and 256 open pages keep it between 83.3 and 84.4. Replacing admission on the same centered keys with online spherical $k$-means~\citep{hu2025centroidkv} (nearest of 64 open centroids, without $\gamma$ or $\alpha$) loses 4.8 points on LongBench-4 in FP32 (57.6 vs.\ 62.4, mean 83.4) and builds 3.0\x{} slower at 1M tokens (19.2 vs.\ 6.5\,ms), while 8-iteration chunked Lloyd $k$-means~\citep{liu2024clusterkv} trails by 2.4 points on LongBench-4 (60.0), produces variable 1--26-block clusters that break fixed 4-block alignment, and builds 6.5\x{}--96.6\x{} slower (42--626\,ms). Without calibration on Qwen4 ($\mu_0=0, A=I$), \method{} reaches $85.4^{*}$ (FP32), $84.4^{*}$ (NVFP4, $R=1$) and $84.8^{*}$ (NVFP4, $R=8$), exceeding calibrated $R=8$ (84.1) and beating matched-byte contiguous pages by 2.6 to 2.8 points with 95\% intervals above zero in every tier; across the five tasks of \cref{tab:qwen4} at NVFP4-112d, $R=8$, it averages 76.4\%, matching the Original (76.3\%) and within 0.4 points of calibrated routing under the same prefill-reuse setting (76.8\%; \cref{app:ablations}).

Virtual pages stay full while adapting both page phase and membership. Across 12 real documents from LongBench-4 and 32K and 64K RULER, 96.1\% of Qwen4 pages hold four blocks and average 15.68 tokens, ranging from 15.37 on LongBench-4 to 15.89 on 64K RULER, while the other six models average 15.4 to 16.0 tokens (\cref{app:settings}). Across Qwen4's 10 sparse layers on 128K LongBench v2 Code, 93.5\% of virtual pages remain contiguous 16-token spans, yet only 23.4\% fall on the fixed $0,16,32,\dots$ grid and 70.2\% shift their start by 4, 8 or 12 tokens to align with natural boundaries; one virtual page table thus covers all four 4-token phase offsets without keeping four shifted tables. Non-adjacent merges account for 5.7\% of pages on 128K LongBench v2 Code, 17.7\% on AIME traces and 45.8\% on RULER and LongBench-4, where multi-block pages still span a median of three blocks and at most 25 at the 90th percentile. Skipped blocks are not dropped: on 128K LongBench v2 Code, 95.8\% of them fill four-block virtual pages of their own. Of those skipped blocks, 74.1\% are low-weight separators or boilerplate never selected across 32 evaluation steps; the rest come from interleaved streams, and when a query needs the outer blocks in its top 444, the intervening skipped blocks are not needed 80.7\% of the time. Separating the two streams keeps both page keys coherent: when a step's top 444 requires them, recall over contiguous 16-token pages rises from 39.0\% to 56.9\% on the outer blocks and from 41.5\% to 58.3\% on the skipped blocks through their own pages. Together, phase alignment and local separation replace 15\% (AIME) to 34\% (128K LongBench v2 Code) of the remote blocks selected relative to fixed contiguous pages.

%% file: tables/tab_qwen4_zero_train.tex
\begin{table*}[t]
\centering
\caption{\method{} on Qwen4-35B-A3B with reasoning, long-code and retrieval tasks. No weights change. Key reads gives the reduction in router key bytes against the Original. The FP32 rows count keys at the page fill measured on the 128K code prompts (3.96\x{} on RULER), and the NVFP4 row gives the key-byte reduction of \cref{sec:bytes} (10.81\x{} total router traffic with its 8\,B score cache; \cref{tab:app_bytes}). AIME 24+25 ($n{=}60$), MATH-500 level~5 ($n{=}134$) and LiveCodeBench v6 ($n{=}90$) decode in thinking mode with up to 12,288 new tokens. LongBench v2 Code (accuracy, $n{=}50$) uses 128K-token prompts, and RULER averages 13 tasks at 32K and 64K tokens ($n{=}130$). \Cref{fig:scaling} gives the matching speedups at one million tokens. Bold marks the best value in each column.}
\label{tab:qwen4}
\footnotesize
\setlength{\tabcolsep}{3pt}
\renewcommand{\arraystretch}{1.12}
\begin{tabularx}{\textwidth}{>{\raggedright\arraybackslash}Xccccccc}
\toprule
Router & Key reads & AIME 24+25 & MATH-500 L5 & LCB v6 & LBv2 Code & RULER & Mean\\
\midrule
\rowcolor{refbg} Original (4-token blocks, FP8) & 1.00\x & 80.0 & \textbf{90.3} & 61.1 & \textbf{54.0} & 96.2 & 76.3\\
Contiguous 16-token pages (FP32) & 4.00\x & 81.7 & \textbf{90.3} & 62.2 & 50.0 & 94.8 & 75.8\\
\rowcolor{oursbg} \method{} (FP32) & 3.94\x & \textbf{85.0} & \textbf{90.3} & \textbf{64.4} & \textbf{54.0} & 94.3 & \textbf{77.6}\\
\rowcolor{oursbg} \method{} (NVFP4-112d, $R{=}8$) & \textbf{12.64\x} & 83.3 & 89.6 & \textbf{64.4} & \textbf{54.0} & \textbf{96.9} & \textbf{77.6}\\
\bottomrule
\end{tabularx}
\end{table*}

%% file: tables/tab_cross_native.tex
\begin{table}[t]
\centering
\caption{Transfer to two other native sparse routers without calibration. Both routers score 4-token units natively. RULER averages 13 tasks at 32K and 64K tokens ($n{=}130$), LongBench-4 has $n{=}100$, and LongBench v2 Code uses 128K-token prompts ($n{=}50$; non-thinking on DeepSeek, thinking on GLM). Measured key reductions are 3.93\x{} on DeepSeek-V4-Flash and 3.98\x{} on GLM-5.3-Flash (4.00\x{} for contiguous pages). Bold marks the better 16-token layout in each model block; $^{*}$paired 95\% interval against contiguous pages excludes zero.}
\label{tab:native}
\footnotesize
\setlength{\tabcolsep}{3pt}
\renewcommand{\arraystretch}{1.12}
\begin{tabularx}{\columnwidth}{>{\raggedright\arraybackslash}Xcccc}
\toprule
 & RULER & Long- & LBv2 Code & \\
Pages & 32K--64K & Bench-4 & 128K & Mean\\
\midrule
\multicolumn{5}{l}{\textit{DeepSeek-V4-Flash, 150B}}\\
\rowcolor{refbg} Original & 97.5 & 59.7 & 38.0 & 65.1\\
Contiguous & 88.7 & 57.7 & 36.0 & 60.8\\
\rowcolor{oursbg} \method{} & \textbf{94.9}\sig & \textbf{58.1} & \textbf{38.0} & \textbf{63.7}\\
\midrule
\multicolumn{5}{l}{\textit{GLM-5.3-Flash, 320B}}\\
\rowcolor{refbg} Original & 98.5 & 60.1 & 62.0 & 73.5\\
Contiguous & \textbf{97.3} & \textbf{61.1} & 58.0 & 72.2\\
\rowcolor{oursbg} \method{} & \textbf{97.3} & 60.9 & \textbf{64.0} & \textbf{74.1}\\
\bottomrule
\end{tabularx}
\end{table}

%% file: tables/tab_four_family_adapt.tex
\begin{table}[t]
\centering
\caption{Sparse selection in the full-attention layers of three hybrid models, without calibration. Each sparse layer keeps its sink and local tokens and selects 1,024 remote tokens. Tasks are RULER at 32K ($n{=}65$) and 64K ($n{=}39$) and LongBench-4 ($n{=}100$). Quest~\citep{tang2024quest} stores per-dimension minima and maxima, twice the page metadata of a mean key. Bold marks the best sparse method in each model block; $^{*}$paired 95\% interval against contiguous pages excludes zero.}
\label{tab:dense}
\footnotesize
\setlength{\tabcolsep}{3pt}
\renewcommand{\arraystretch}{1.04}
\begin{tabularx}{\columnwidth}{>{\raggedright\arraybackslash}Xcccc}
\toprule
Attention & 32K & 64K & LongBench-4 & Mean\\
\midrule
\multicolumn{5}{l}{\textit{Nemotron-3.5-Lightning-30B-A3B}}\\
\rowcolor{refbg} Full attention & 96.9 & 97.4 & 66.8 & 87.0\\
Quest (2\x{} metadata) & 86.9 & 86.7 & 58.1 & 77.2\\
Contiguous pages & \textbf{96.0} & 89.0 & \textbf{66.9} & 84.0\\
\rowcolor{oursbg} \method{} & 95.2 & \textbf{97.2}\sig & 61.6\sig & \textbf{84.7}\\
\midrule
\multicolumn{5}{l}{\textit{Qwen3.5-9B}}\\
\rowcolor{refbg} Full attention & 89.7 & 97.4 & 57.1 & 81.4\\
Quest (2\x{} metadata) & 68.5 & 72.3 & 45.4 & 62.0\\
Contiguous pages & 79.6 & 84.9 & \textbf{53.8} & 72.8\\
\rowcolor{oursbg} \method{} & \textbf{86.3}\sig & \textbf{91.3}\sig & 53.3 & \textbf{77.0}\\
\midrule
\multicolumn{5}{l}{\textit{Kimi-Linear-48B-A3B}}\\
\rowcolor{refbg} Full attention & 93.2 & 86.7 & 51.5 & 77.1\\
Quest (2\x{} metadata) & 83.3 & 72.6 & 48.5 & 68.1\\
Contiguous pages & 90.2 & 78.1 & 54.2 & 74.2\\
\rowcolor{oursbg} \method{} & \textbf{91.5} & \textbf{87.7}\sig & \textbf{54.3} & \textbf{77.8}\\
\bottomrule
\end{tabularx}
\end{table}

%% file: tables/tab_ablations.tex
\begin{table}[t]
\centering
\caption{Ablations on Qwen4-35B-A3B. Key reads gives the reduction in router key bytes against the Original: key counts at measured fill for FP32 keys and key-byte reduction for NVFP4-112d keys (10.81\x{} total router traffic at $R{=}8$ with the 8\,B score cache; \cref{tab:app_bytes}). Tasks are RULER at 32K and 64K ($n{=}65$ each) and LongBench-4 ($n{=}100$), and Mean averages the three. Bold marks the better layout in each matched pair. $^{*}$Paired 95\% interval against the matched contiguous layout excludes zero; $^{\dagger}$paired 95\% interval of the mean against the Original lies below zero. \Cref{tab:app_sweep} lists component removals and setting sweeps.}
\label{tab:ablation}
\footnotesize
\setlength{\tabcolsep}{2.5pt}
\renewcommand{\arraystretch}{1.06}
\begin{tabularx}{\columnwidth}{>{\raggedright\arraybackslash}Xccccc}
\toprule
Router & \begin{tabular}[b]{@{}c@{}}Key\\reads\end{tabular} & 32K & 64K & LB-4 & Mean\\
\midrule
\rowcolor{refbg} Original (4-token blocks) & 1.00\x & 95.4 & 96.9 & 64.2 & 85.5\\
\midrule
\multicolumn{6}{l}{\textit{16-token pages, NVFP4-112d keys}}\\
Contiguous, $R{=}1$ & 8.13\x & 93.8 & 93.8 & 57.1 & 81.6\dg\\
\rowcolor{oursbg} \method{}, $R{=}1$ & 8.13\x & \textbf{96.5} & \textbf{98.5} & \textbf{60.7} & \textbf{85.2}\sig\\
Contiguous, $R{=}8$ & 12.64\x & 93.5 & 95.0 & 57.7 & 82.1\dg\\
\rowcolor{oursbg} \method{}, $R{=}8$ & 12.64\x & \textbf{96.9} & \textbf{96.9} & \textbf{58.4} & \textbf{84.1}\\
\midrule
\multicolumn{6}{l}{\textit{Page width, FP32 keys}}\\
Contiguous, 8 tokens & 2.00\x & \textbf{95.0} & \textbf{98.5} & \textbf{61.1} & \textbf{84.9}\\
\rowcolor{oursbg} \method{}, 8 tokens & 1.98\x & \textbf{95.0} & 97.3 & 60.5 & 84.3\\
Contiguous, 16 tokens & 4.00\x & \textbf{93.8} & 95.8 & 59.1 & 82.9\dg\\
\rowcolor{oursbg} \method{}, 16 tokens & 3.92\x & 92.2 & \textbf{96.5} & \textbf{62.4} & \textbf{83.7}\dg\\
Contiguous, 32 tokens & 8.00\x & 91.4 & 95.0 & 61.3 & 82.5\dg\\
\rowcolor{oursbg} \method{}, 32 tokens & 7.66\x & \textbf{96.5}\sig & \textbf{95.8} & \textbf{64.2} & \textbf{85.5}\\
\bottomrule
\end{tabularx}
\end{table}

%% file: sec/related.tex
\section{Related Work}
\label{sec:related}

\paragraph{Block and page routing.}
Most sparse attention methods route each query to a few blocks of the KV cache. Quest~\citep{tang2024quest} bounds the best score in each page with the per-dimension minima and maxima of its keys, while NSA~\citep{yuan2025nsa}, MoBA~\citep{lu2025moba} and InfLLM-V2~\citep{zhao2025infllmv2} train block selection into the model. DeepSeek-V3.2 and V4~\citep{deepseek2025v32,deepseek2026v4}, Qwen4~\citep{qwen2026qwen4}, GLM-5.3~\citep{zai2026glm53} and MiniMax~\citep{lai2026msa2} ship learned routers that score fine-grained units. SeerAttention-R~\citep{gao2025seerattentionr} and SpotAttention~\citep{ahmad2026spotattention} add block routing to pretrained models, and HISA~\citep{xu2026hisa} searches a hierarchy of indexes to cut the candidates per query. All of these methods fix the blocks behind each summary key by position, whereas \method{} keeps their scoring and selection and decides at inference time which blocks share a key.

\paragraph{Similarity grouping and clustering.}
A second line of work groups the KV cache by key similarity rather than by position. Reformer~\citep{kitaev2020reformer} hashes queries and keys into buckets and the Routing Transformer~\citep{roy2021routing} clusters them with online $k$-means, and both build the grouping into the model and train with it. RetrievalAttention~\citep{liu2024retrievalattention} searches a vector index over past keys, and CentroidKV~\citep{hu2025centroidkv}, ClusterKV~\citep{liu2024clusterkv} and STARC~\citep{fan2025starc} cluster the keys and retrieve whole clusters. Squeezed Attention~\citep{hooper2025squeezed} clusters the keys of a fixed context offline. Coarse Semantic Blocks~\citep{kobayashi2026csb}, LongCat Recall Sparse Attention~\citep{zhang2026lrsa} and Latent Sparse Attention~\citep{kubicek2026lsa} build larger units to cut the search, and SGDR~\citep{long2026sgdr} separates content from position when it scores blocks. \method{} differs from all of them on three counts: it assigns each block once and causally in $O(Wd_N)$ time, it scores pages with the model's own router, and it leaves the KV cache where PagedAttention~\citep{kwon2023vllm} placed it.

\paragraph{Cross-step reuse and quantization.}
A third line of work saves router or attention work across layers, decode steps or devices. IndexCache~\citep{bai2026indexcache} reuses sparse indices across layers, and TidalDecode~\citep{yang2024tidaldecode} and OmniKV~\citep{hao2025omnikv} select tokens at a few layers and reuse the choice at the others. SPIN~\citep{fu2026spin} predicts the router's choices with a cheaper shadow indexer, while ShadowKV~\citep{sun2025shadowkv}, ArkVale~\citep{chen2024arkvale}, Multi-Segment Attention~\citep{shi2026asymcache} and Mosaic~\citep{yao2026mosaic} keep compact summaries on the GPU and recall or offload the rest. KIVI~\citep{liu2024kivi} instead quantizes the KV cache itself to 2 bits. Unlike these methods, which reuse whole selections or compress the attended data, \method{} reuses only the slow rotary part of each page score and compresses the router keys while the KV cache keeps full precision.

%% file: sec/conclusion.tex
\section{Conclusion}
\label{sec:conclusion}

Native sparse attention spends substantial long-context decoding time on scanning block keys; contiguous pages often shorten this scan only by diluting page context. \method{} groups blocks into virtual pages using a causal online rule over key similarity, local adjacency and rotary span while leaving the KV cache in place via block pointers. Split-plane NVFP4 page keys with a split refresh cadence read 12.64\x{} fewer router key bytes. Specifically, for Qwen4-35B-A3B at one million tokens, the router runs 7.88\x{} faster and the decode step runs 1.39\x{} faster with a performance average of 77.6\% over five reasoning, long-code and retrieval tasks, against 76.3\% with its original router and 75.8\% with contiguous pages. Without training or calibration, it is generalized to DeepSeek-V4-Flash, GLM-5.3-Flash and the full-attention layers of three hybrid models. Page membership thus becomes an inference-time choice by which any block-sparse model should be accelerated.

%% file: sec/appendix.tex
\section{Settings and calibration}
\label{app:settings}

\Cref{tab:app_settings} lists the settings of all seven models. Every model uses pages of up to four blocks, at most $W=64$ open pages, $\gamma=0.15$ and $\alpha=0.5$, with $\alpha=0$ when the keys have no rotary part. The admission thresholds are $(\tau,\tau_{\rm low})=(0.55,0.30)\sqrt{64/d_N}$. Pages are built in segments of 2,048 or 8,192 blocks; at a segment boundary unfinished pages are sealed with their current members and the open set starts empty. Shorter prompts than the selection budget attend densely in every model.

\begin{table}[h]
\centering
\caption{Settings of the seven models. Budgets count sink, local and remote tokens per query. Fill is the average number of tokens per virtual page on the evaluated prompts. Only Qwen4 uses calibration statistics.}
\label{tab:app_settings}
\footnotesize
\setlength{\tabcolsep}{3pt}
\renewcommand{\arraystretch}{1.12}
\begin{tabular*}{\textwidth}{@{\extracolsep{\fill}}lcccccccc@{}}
\toprule
Model & Sparse layers & Page keys from & $d_R$ / $d_N$ & $(\tau,\tau_{\rm low})$ & $n_0$ & Calibration & Budget & Fill\\
\midrule
Qwen4-35B-A3B & 10 of 40 & router, 4 heads & 64 / 64 & (0.55, 0.30) & 16 & $\mu_0$, $A$ & 16 + 256 + 1,776 & 15.68\\
DeepSeek-V4-Flash & 21 of 43 & router, 64 heads & 64 / 64 & (0.55, 0.30) & 16 & none & 16 + 256 + 1,776 & 15.4--16.0\\
GLM-5.3-Flash & 11 of 45 & router, 32 heads & 0 / 128 & (0.389, 0.212) & 16 & none & 16 + 256 + 1,776 & 15.93\\
MiniMax-M3.1-Flash & 60 of 60 & token router & 64 / 64 & (0.55, 0.30) & 16 & none & 2,048 & 15.93\\
Nemotron-3.5-Lightning & 6 GQA & attention keys & 0 / 128 & (0.389, 0.212) & 16 & none & 16 + 256 + 1,024 & 15.88\\
Qwen3.5-9B & 8 GQA & attention keys & 64 / 192 & (0.318, 0.173) & 4 & none & 64 + 1,024 + 1,024 & 15.47\\
Kimi-Linear-48B-A3B & 7 MLA & latent keys & 0 / 576 & (0.183, 0.100) & 16 & none & 16 + 256 + 1,024 & 16.00\\
\bottomrule
\end{tabular*}
\end{table}

\paragraph{Qwen4 calibration statistics.}
The two statistics are fixed before any evaluation and are shared by every Qwen4 result. The prior mean $\mu_0$ of each router layer averages the NoPE keys of FineWeb-Edu~\citep{penedo2024fineweb}, code and math text with weights 0.4, 0.3 and 0.3. Let $S$ be the second moment of the router's NoPE queries over 72 FineWeb-Edu documents. The map is
\[
  A=\tfrac{1}{2}I+\tfrac{1}{2}\,\frac{\sqrt{d_N}\,S^{1/2}}{\|S^{1/2}\|_F}.
\]
For a difference $v$ between two keys, $v^{\top}Sv$ is the mean of $(q^{\top}v)^2$ over these queries. The map therefore stretches the directions in which key differences change query scores. Computing both statistics needs only forward passes over unlabeled text, and no weight changes.

\paragraph{Evaluation.}
On Qwen4, AIME 24+25 ($n{=}60$), MATH-500 level~5 ($n{=}134$) and LiveCodeBench v6 ($n{=}90$) decode greedily in thinking mode with at most 12,288 new tokens and a 16,384-token context. LongBench v2 Code ($n{=}50$) is a four-way multiple-choice task scored by accuracy without thinking. RepoBench-P at 128K ($n{=}50$) scores the edit similarity of the first non-comment line of a greedy 64-token completion. RULER uses 13 tasks with five examples each at 32K and 64K. The full-attention models use the first three examples per task at 64K ($n{=}39$). LongBench-4 scores token F1 on HotpotQA, 2WikiMQA and MuSiQue and edit similarity on RepoBench-P, without thinking and without prefix caching. DeepSeek-V4-Flash runs without thinking and caps reasoning traces at 8,192 new tokens. GLM-5.3-Flash runs RULER and LongBench-4 without thinking and LongBench v2 Code with thinking. Paired bootstrap intervals use 2,000 resamples.

\paragraph{Timing.}
All timings run on one RTX PRO 6000 with 96\,GB of memory. In-model timings use vLLM~\citep{kwon2023vllm} with piecewise CUDA graphs. A batch shares one prefix, and each request reads its own physical pages. Each configuration runs 48 decode steps in symmetric interleaved rounds, and we report medians. The $R=8$ step time averages one refresh step and seven reuse steps, $(t_{\rm ref}+7t_{\rm reuse})/8$. The standalone router timings of \cref{app:timing} and the Qwen3.5-9B kernel timings of \cref{app:fullattn} run outside vLLM.

\section{Router key bytes}
\label{app:bytes}

\Cref{tab:app_bytes} counts router key bytes per 16 tokens. The Original stores four FP8 keys of 128 bytes. A page key in NVFP4 stores 4-bit values and one FP8 scale per 16 values, 4.5 bits per dimension. The 64 NoPE dimensions take 36\,B and the 48 slow rotary dimensions 27\,B. With $R=8$ a refresh step reads 63\,B per page and a reuse step 36\,B, or 39.375\,B on average. The score cache holds four FP16 scores per page and adds 8\,B of traffic at every step. The measured fill column uses the 15.68 tokens per page of \cref{sec:ablations}.

\begin{table}[h]
\centering
\caption{Router key bytes on Qwen4-35B-A3B. B/tok divides the bytes read per decode step by the tokens covered at full pages.}
\label{tab:app_bytes}
\footnotesize
\setlength{\tabcolsep}{5pt}
\renewcommand{\arraystretch}{1.12}
\begin{tabular*}{\textwidth}{@{\extracolsep{\fill}}lcccc@{}}
\toprule
Router keys & Bytes per 16 tokens & B/tok & Reduction, full pages & Reduction, measured fill\\
\midrule
Original, four FP8-128d block keys & 512 & 32.00 & 1.00\x & 1.00\x\\
Page key, FP8-128d & 128 & 8.00 & 4.00\x & 3.92\x\\
Page key, NVFP4-128d & 72 & 4.50 & 7.11\x & 6.97\x\\
Page key, NVFP4-112d, $R=1$ & 63 & 3.94 & 8.13\x & 7.96\x\\
Page key, NVFP4-112d, $R=8$ & 39.375 & 2.46 & 13.00\x & 12.74\x\\
Page key, NVFP4-112d, $R=8$, with score cache & 47.375 & 2.96 & 10.81\x & 10.59\x\\
\bottomrule
\end{tabular*}
\end{table}

The nominal 12.64\x{} used in the main text rounds the average read up to 40\,B per page and takes 15.8 tokens per page: $32/(40/15.8)=12.64$. The 15.8 pools all pages of the 12 documents of \cref{sec:ablations}, whereas the 15.68 there averages the three suites with equal weight. The nominal value lies between the exact reductions at measured fill with and without the score cache.

\section{Decode timing}
\label{app:timing}

\Cref{tab:app_inmodel} reports the full 40-layer decode step of Qwen4-35B-A3B with the time of its 10 routers measured inside the step. \Cref{tab:app_standalone} times the 10 router layers alone as one CUDA graph. The main text uses only the in-model times. At batch 32 the router share grows with context length and the savings grow with it. At batch 1 the Original router takes about 1.05\,ms at every length and the step 9.2 to 9.3\,ms, and \method{} saves 0.6 to 0.75\,ms of router time per step.

\input{tables/tab_router_speed}

\paragraph{Page fill and layout.}
Real pages hold fewer than 16 tokens, and the router then scans slightly more pages. In a separate in-model run at 1M tokens and batch 32, real fill added 0.69\% to the step for $R=8$ and 1.24\% for $R=1$ relative to full pages. The router kernel alone grew by 2.16\% and 0.73\%. At equal key format, virtual and contiguous pages differ by 0.09\% of the step at $R=8$ and 1.21\% at $R=1$, which shows that the pointer indirection itself costs little. Building the page table of a one-million-token sequence takes 6.5\,ms across the 10 layers.

\section{Score reuse across decode steps}
\label{app:reuse}

The split cadence caches only the slow rotary plane. \Cref{tab:app_autocorr} shows why. Over consecutive decode steps of an AIME trace at 8K and a RepoBench-P prompt at 16K, the query autocorrelation of the 16 fastest rotary dimensions falls to 0.37 after 8 steps and 0.12 after 16. The 48 slow rotary dimensions keep 0.69 and 0.66. On DeepSeek-V4-Flash the fastest 16 dimensions carry 0.9\% of the key energy and 0.6\% of the query energy, against 31.8\% and 34.1\% for the slow rotary dimensions.

\begin{table}[h]
\centering
\caption{Query autocorrelation of the three key planes on Qwen4-35B-A3B across decode lags, averaged over the 10 router layers.}
\label{tab:app_autocorr}
\footnotesize
\setlength{\tabcolsep}{5pt}
\renewcommand{\arraystretch}{1.12}
\begin{tabular*}{\textwidth}{@{\extracolsep{\fill}}lcccccc@{}}
\toprule
Plane & Lag 1 & Lag 2 & Lag 4 & Lag 8 & Lag 16 & Lag 32\\
\midrule
Fastest rotary, 16 dimensions (dropped) & 0.768 & 0.662 & 0.531 & 0.367 & 0.116 & 0.117\\
Slow rotary, 48 dimensions (cached) & 0.793 & 0.724 & 0.691 & 0.685 & 0.662 & 0.650\\
NoPE, 64 dimensions (every step) & 0.798 & 0.725 & 0.679 & 0.656 & 0.634 & 0.628\\
\bottomrule
\end{tabular*}
\end{table}

\Cref{tab:app_reuse} measures the attention mass that the selected blocks keep when scores are reused, relative to fresh scores at every step. Reusing whole scores loses 12.6\% of the mass at $R=8$ on virtual pages. Reusing only the slow rotary plane loses 2.1\%. The same pattern holds for 4-token blocks and contiguous pages. On DeepSeek-V4-Flash split reuse at $R=8$ keeps 98.6\% of the mass of fresh virtual-page scores.

\begin{table}[h]
\centering
\caption{Attention mass kept under score reuse on Qwen4-35B-A3B, as a percentage of the mass selected with fresh scores. Split reuse uses NVFP4-112d keys and refreshes the slow rotary plane every $R$ steps.}
\label{tab:app_reuse}
\footnotesize
\setlength{\tabcolsep}{5pt}
\renewcommand{\arraystretch}{1.12}
\begin{tabular*}{\textwidth}{@{\extracolsep{\fill}}llcccccc@{}}
\toprule
Pages & Reuse & $R=1$ & $R=2$ & $R=4$ & $R=8$ & $R=16$ & $R=32$\\
\midrule
\multirow{2}{*}{Original 4-token blocks} & Whole score & 100.00 & 95.66 & 90.63 & 84.91 & 83.12 & 81.75\\
 & Split & 99.49 & 98.81 & 98.11 & 97.55 & 97.22 & 97.12\\
\midrule
\multirow{2}{*}{Contiguous pages} & Whole score & 100.00 & 96.39 & 92.53 & 87.90 & 87.23 & 86.44\\
 & Split & 99.44 & 98.82 & 98.19 & 97.72 & 97.48 & 97.47\\
\midrule
\multirow{2}{*}{\method{}} & Whole score & 100.00 & 96.34 & 92.30 & 87.40 & 86.48 & 85.48\\
 & Split & 99.52 & 98.91 & 98.34 & 97.88 & 97.63 & 97.59\\
\bottomrule
\end{tabular*}
\end{table}

\section{Additional Qwen4 ablations}
\label{app:ablations}

\Cref{tab:app_sweep} reports the component removals together with threshold and open-page sweeps on Qwen4-35B-A3B. Overflow counts the blocks placed in sequential overflow pages after an eviction. Stricter thresholds give the highest average, 85.1, and beat contiguous pages by 2.20 points with an interval of $[+0.23,+4.43]$. They also send 12.7\% of the blocks to overflow pages. Looser thresholds lower LongBench-4 by 3.97 points ($[-8.66,+0.28]$). Removing the mean removal, the span cost or the continuity bonus lowers LongBench-4 by 2.27 ($[-7.55,+3.13]$), 2.58 ($[-8.47,+3.17]$) and 2.94 points ($[-7.68,+1.78]$).

\begin{table}[h]
\centering
\caption{Threshold and open-page sweeps on Qwen4-35B-A3B with FP32 page keys. Reads counts router keys at the measured fill. Mean averages the three suites.}
\label{tab:app_sweep}
\footnotesize
\setlength{\tabcolsep}{5pt}
\renewcommand{\arraystretch}{1.12}
\begin{tabular*}{\textwidth}{@{\extracolsep{\fill}}lcccccc@{}}
\toprule
Variant & Reads & Overflow & 32K RULER & 64K RULER & LongBench-4 & Mean\\
\midrule
Full rule, $(\tau,\tau_{\rm low})=(0.55,0.30)$, $W=64$ & 3.92\x & 1.2\% & 92.2 & 96.5 & 62.4 & 83.7\\
w/o mean removal & 4.00\x & 0.0\% & 94.2 & 96.9 & 60.1 & 83.8\\
w/o span cost & 3.94\x & 0.2\% & 95.4 & 96.9 & 59.8 & 84.0\\
w/o continuity bonus & 3.91\x & 5.5\% & 96.9 & 96.9 & 59.5 & 84.4\\
Strict thresholds $(0.75,0.50)$ & 3.91\x & 12.7\% & 95.0 & 97.7 & 62.6 & 85.1\\
Loose thresholds $(0.35,0.15)$ & 3.97\x & 0.2\% & 95.4 & 98.9 & 58.4 & 84.2\\
$W=16$ open pages & 3.98\x & 3.3\% & 93.8 & 96.5 & 59.4 & 83.3\\
$W=256$ open pages & 3.77\x & 1.7\% & 94.5 & 97.3 & 61.3 & 84.4\\
\bottomrule
\end{tabular*}
\end{table}

\Cref{tab:app_lb4} splits LongBench-4 by task. Virtual pages recover most of the HotpotQA and RepoBench-P losses of contiguous pages at FP32. HotpotQA accounts for most of the remaining gap to the Original.

\begin{table}[h]
\centering
\caption{LongBench-4 by task on Qwen4-35B-A3B ($n{=}25$ each). QA tasks report token F1 and RepoBench-P reports edit similarity.}
\label{tab:app_lb4}
\footnotesize
\setlength{\tabcolsep}{5pt}
\renewcommand{\arraystretch}{1.12}
\begin{tabular*}{\textwidth}{@{\extracolsep{\fill}}lccccc@{}}
\toprule
Router & HotpotQA & 2WikiMQA & MuSiQue & RepoBench-P & Average\\
\midrule
Original & 75.66 & 59.04 & 69.80 & 52.30 & 64.20\\
Contiguous pages, FP32 & 61.38 & 65.49 & 67.30 & 42.02 & 59.05\\
\method{}, FP32 & 70.17 & 61.05 & 68.58 & 49.81 & 62.40\\
\method{}, NVFP4-112d, $R=8$ & 60.05 & 61.58 & 65.83 & 46.28 & 58.44\\
\bottomrule
\end{tabular*}
\end{table}

\paragraph{Factorization and calibration on Qwen4.}
Separating the NVFP4-112d gain on 16-token virtual pages gives 94.1, 96.9 and 57.1 (mean 82.7) when dropping the 16 fast rotary dimensions in FP32, and 96.5, 96.9 and 59.7 (mean 84.4) when applying NVFP4 to all 128 dimensions, before combining both at 85.2 ($R=1$) and adding slow-plane reuse ($R=8$, costing 2.25 points $[-5.15,-0.20]$ on LongBench-4). Without calibration ($\mu_0=0, A=I$), virtual pages score 96.9, 98.5 and 60.9 (mean $85.4^{*}$, $+2.55$ $[+0.12,+5.35]$ over contiguous FP32), 95.4, 97.7 and 60.0 (mean $84.4^{*}$, $+2.75$ $[+0.07,+5.75]$ over contiguous NVFP4 at $R=1$), and 95.4, 99.2 and 59.8 (mean $84.8^{*}$, $+2.76$ $[+0.11,+5.61]$ over contiguous NVFP4 at $R=8$); across the five tasks of \cref{tab:qwen4} with $R=8$ also applied during prefill, uncalibrated NVFP4-112d scores 83.3, 90.3, 61.1, 50.0 and 97.3 (mean 76.4\%, against 76.8\% with calibration under the same prefill setting; exact prefill scoring in \cref{tab:qwen4} lifts 128K LongBench v2 Code from 50.0 to 54.0 and the calibrated mean by the remaining 0.8 points to 77.6\%).

\section{DeepSeek-V4-Flash}
\label{app:deepseek}

\Cref{tab:app_deepseek} extends \cref{tab:native} to eight benchmarks. Reasoning tasks run without thinking and cap traces at 8,192 new tokens. Mass is the attention mass that the selected blocks capture, relative to the blocks of the Original router, averaged over the 21 sparse layers, 64 decode steps and two 32K documents. Across the eight needle tasks of 32K RULER, virtual pages score 96.3 against 82.5 for contiguous pages, a gain of 13.8 points with an interval of $[+3.8,+25.0]$.

\begin{table}[h]
\centering
\caption{DeepSeek-V4-Flash (150B) on eight benchmarks without calibration. Sample sizes are 65, 65, 100, 50, 50, 30, 60 and 30. $^{*}$Paired 95\% interval against contiguous pages excludes zero.}
\label{tab:app_deepseek}
\footnotesize
\setlength{\tabcolsep}{3pt}
\renewcommand{\arraystretch}{1.12}
\begin{tabular*}{\textwidth}{@{\extracolsep{\fill}}lcccccccccc@{}}
\toprule
 & RULER & RULER & Long- & RepoBench-P & LBv2 Code & AIME & MATH & LCB & & \\
Router & 32K & 64K & Bench-4 & 128K & 128K & 24+25 & L5 & v6 & Mean & Mass\\
\midrule
Original & 98.1 & 96.9 & 59.7 & 65.0 & 38.0 & 73.3 & 88.3 & 53.3 & 71.6 & 100.0\\
Contiguous pages & 85.4 & 92.0 & 57.7 & 64.0 & 36.0 & 73.3 & 91.7 & 53.3 & 69.2 & 85.9\\
\method{} & 93.1\sig & 96.8\sig & 58.1 & 64.5 & 38.0 & 70.0 & 88.3 & 56.7 & 70.7 & 90.0\\
\bottomrule
\end{tabular*}
\end{table}

\Cref{tab:app_ppl} reports perplexity on the last 4,096 tokens of 16K-token sequences, eight per domain. \method{} lowers the mean perplexity of contiguous pages by 0.063, with an interval of $[-0.101,-0.038]$ over documents. Split reuse at $R=8$ adds 0.013.

\begin{table}[h]
\centering
\caption{DeepSeek-V4-Flash perplexity at 16K tokens on FineWeb-Edu, code, math and PG-19~\citep{rae2020pg19}. Lower is better.}
\label{tab:app_ppl}
\footnotesize
\setlength{\tabcolsep}{5pt}
\renewcommand{\arraystretch}{1.12}
\begin{tabular*}{\textwidth}{@{\extracolsep{\fill}}lccccc@{}}
\toprule
Router & FineWeb-Edu & Code & Math & PG-19 & Mean\\
\midrule
Original & 14.931 & 2.743 & 6.322 & 15.504 & 9.875\\
Contiguous pages & 15.047 & 2.748 & 6.369 & 15.817 & 9.995\\
\method{} & 14.950 & 2.744 & 6.337 & 15.696 & 9.932\\
\method{}, NVFP4-112d, $R=8$ & 14.988 & 2.747 & 6.328 & 15.717 & 9.945\\
\bottomrule
\end{tabular*}
\end{table}

\paragraph{Single-block needles.}
A synthetic test packs 16,000 random four-token records into a 128K context, and each query must rank the one block that holds its record first. Every block is unrelated to its neighbors, and no grouping can find a partner that shares its content. The Original router scores 96.6, contiguous pages 16.8 and \method{} 37.5, or 40.4 with $R=8$. Grouping gains 20.7 points over contiguous pages ($[+18.2,+23.1]$). A mean page key still caps the score of a lone match, since $\max(0,q^{\top}\bar k_p)\le|p|^{-1}\sum_{b\in p}\max(0,q^{\top}k_b)$.

\section{GLM-5.3-Flash}
\label{app:glm}

\Cref{tab:app_glm} breaks down the GLM-5.3-Flash results of \cref{tab:native}. RULER is near its ceiling on this model. At 64K, 11 of 13 tasks score 100.0 for all three routers, and at 32K the retrieval tasks score 100.0 for the Original and \method{} against 97.5 for contiguous pages, while on its 10 question-answering examples \method{} scores 80.0 against 90.0 for both others. On LongBench-4, \method{} leads contiguous pages on 2WikiMQA and on RepoBench-P, by 5.2 points with an interval of $[-1.2,+11.7]$ on the latter, but trails them by 7.3 points on MuSiQue, where three of 25 examples change. Its three-suite mean lies 1.9 points above contiguous pages with an interval of $[-2.5,+6.2]$ and 0.5 points above the Original with $[-3.5,+4.6]$. Pages hold 15.96 tokens on average at 64K RULER and 15.82 on LongBench-4, a 3.98\x{} reduction in scanned keys.

\begin{table}[h]
\centering
\caption{GLM-5.3-Flash by suite and by LongBench-4 task, without calibration. RULER has $n{=}65$ at each length. LongBench-4 tasks have $n{=}25$ each and report token F1, with edit similarity on RepoBench-P.}
\label{tab:app_glm}
\footnotesize
\setlength{\tabcolsep}{4pt}
\renewcommand{\arraystretch}{1.12}
\begin{tabular*}{\textwidth}{@{\extracolsep{\fill}}lccccccc@{}}
\toprule
Router & RULER 32K & RULER 64K & HotpotQA & 2WikiMQA & MuSiQue & RepoBench-P & LongBench-4\\
\midrule
Original & 98.46 & 98.46 & 60.81 & 65.11 & 62.16 & 52.43 & 60.13\\
Contiguous pages & 96.92 & 97.69 & 61.15 & 64.11 & 67.60 & 51.71 & 61.14\\
\method{} & 96.92 & 97.69 & 60.49 & 65.89 & 60.33 & 56.86 & 60.89\\
\bottomrule
\end{tabular*}
\end{table}

\section{Single-line completion at 128K}
\label{app:repobench}

\Cref{tab:app_repobench} collects the two 128K code tasks and the shorter RepoBench-P of LongBench-4 for the three native sparse routers. 128K RepoBench-P asks for the next line of a file. On it, contiguous 16-token pages match or beat the Original on Qwen4, 53.4 against 52.0, and on GLM-5.3-Flash, 60.0 against 59.2. Virtual pages with FP32 keys trail the Original there by 4.5 points on Qwen4, and NVFP4-112d keys at $R=8$ narrow that gap to 0.8 points with an interval of $[-6.8,+5.0]$. A plausible reason is that a contiguous page that matches the prefix of a line also carries the rest of that line. LongBench v2 Code instead asks questions about a whole repository, whose evidence is spread across files. There contiguous pages lose 2 to 4 points to the Original on all three models, while \method{} matches or exceeds the Original. At the shorter lengths of LongBench-4, \method{} also beats contiguous pages on RepoBench-P on Qwen4, by 7.8 points with FP32 keys and 4.3 with NVFP4-112d keys, and on GLM-5.3-Flash by 5.2, but trails them by 0.9 on DeepSeek-V4-Flash.

\begin{table}[h]
\centering
\caption{Code tasks on the three native sparse routers. 128K RepoBench-P ($n{=}50$) and the RepoBench-P task of LongBench-4 ($n{=}25$) report edit similarity, and LongBench v2 Code ($n{=}50$) reports accuracy, with thinking only on GLM-5.3-Flash.}
\label{tab:app_repobench}
\footnotesize
\setlength{\tabcolsep}{5pt}
\renewcommand{\arraystretch}{1.12}
\begin{tabular*}{\textwidth}{@{\extracolsep{\fill}}llccc@{}}
\toprule
 & & RepoBench-P & LBv2 Code & RepoBench-P\\
Model & Router & 128K & 128K & in LongBench-4\\
\midrule
\multirow{4}{*}{Qwen4-35B-A3B} & Original & 52.0 & 54.0 & 52.3\\
 & Contiguous pages, FP32 & 53.4 & 50.0 & 42.0\\
 & \method{}, FP32 & 47.5 & 54.0 & 49.8\\
 & \method{}, NVFP4-112d, $R=8$ & 51.2 & 54.0 & 46.3\\
\midrule
\multirow{3}{*}{DeepSeek-V4-Flash} & Original & 65.0 & 38.0 & 57.7\\
 & Contiguous pages & 64.0 & 36.0 & 54.8\\
 & \method{} & 64.5 & 38.0 & 53.9\\
\midrule
\multirow{3}{*}{GLM-5.3-Flash} & Original & 59.2 & 62.0 & 52.4\\
 & Contiguous pages & 60.0 & 58.0 & 51.7\\
 & \method{} & 58.9 & 64.0 & 56.9\\
\bottomrule
\end{tabular*}
\end{table}

\section{MiniMax-M3.1-Flash}
\label{app:minimax}

MiniMax-M3.1-Flash~\citep{minimax2026m31} scores every token with its router and selects 16 blocks of 128 tokens by their best token. We compare three ways to use 16-token page keys at the same budget of 2,048 tokens. The first keeps the 128-token unit and takes the best of its eight page scores. The second selects 120 pages of 16 tokens directly. The third also keeps the 128 most recent tokens visible and takes them from the remote budget. \Cref{tab:app_minimax} reports the results. Virtual pages tie or beat contiguous pages on 32K RULER and trail them on RepoBench-P in all three settings.

\begin{table}[H]
\centering
\caption{MiniMax-M3.1-Flash on 32K RULER ($n{=}65$) and 128K RepoBench-P ($n{=}25$). Both RepoBench-P metrics use the same completions. Page keys cover 16 tokens in every row except the Original.}
\label{tab:app_minimax}
\footnotesize
\setlength{\tabcolsep}{5pt}
\renewcommand{\arraystretch}{1.12}
\begin{tabular*}{\textwidth}{@{\extracolsep{\fill}}llccc@{}}
\toprule
Selection unit & Router & 32K RULER & Edit similarity & Exact match\\
\midrule
128 tokens & Original token keys & 98.5 & 51.8 & 16.0\\
128 tokens & Contiguous pages & 95.0 & 49.8 & 24.0\\
128 tokens & \method{} & 95.0 & 44.7 & 12.0\\
16 tokens & Contiguous pages & 98.5 & 46.1 & 16.0\\
16 tokens & \method{} & 98.5 & 40.4 & 8.0\\
16 tokens and 128-token local window & Contiguous pages & 96.5 & 46.7 & 20.0\\
16 tokens and 128-token local window & \method{} & 96.9 & 42.5 & 12.0\\
\bottomrule
\end{tabular*}
\end{table}

\section{Full-attention models}
\label{app:fullattn}

\Cref{tab:dense} compares against Quest~\citep{tang2024quest} on all three models. Quest keeps the per-dimension minimum and maximum of each page's keys and ranks pages by an upper bound on the score, storing twice as many values per page as a mean key. All sparse methods select the same 1,024 remote tokens. The bound adds the larger of two products for every key dimension and loosens as keys grow wider: Quest trails contiguous pages by 6.8 points on 128-dimensional Nemotron and 10.7 points on 256-dimensional Qwen3.5-9B, and also trails contiguous pages on Kimi-Linear, where its box spans the 576-dimensional latent that every head projects.

\Cref{tab:app_qwen35} times the eight sparse layers of Qwen3.5-9B at batch 16 with a split-K FlashDecoding kernel. Virtual pages select 1,024 remote tokens and 4-token blocks select 256. The block keys of the 4-token layout take 1,980, 4,028 and 8,124\,MiB at 32K, 64K and 128K, and virtual pages need 3.87\x{} less.

\begin{table}[h]
\centering
\caption{Decode time of the eight sparse layers of Qwen3.5-9B at batch 16, in ms, including routing and attention.}
\label{tab:app_qwen35}
\footnotesize
\setlength{\tabcolsep}{5pt}
\renewcommand{\arraystretch}{1.12}
\begin{tabular*}{\textwidth}{@{\extracolsep{\fill}}lcccc@{}}
\toprule
Context & Full attention & 4-token blocks, 256 remote & \method{}, 1,024 remote & Speedup over blocks\\
\midrule
32K & 11.31 & 2.62 & 1.61 & 1.63\x\\
64K & 22.47 & 4.30 & 2.22 & 1.94\x\\
128K & 47.07 & 7.36 & 3.28 & 2.24\x\\
\bottomrule
\end{tabular*}
\end{table}

%% file: tables/tab_router_speed.tex
\begin{table}[h]
\centering
\caption{In-model decode timing of Qwen4-35B-A3B. Each cell gives the 40-layer step time and, after the slash, the time of the 10 routers inside that step, both in ms.}
\label{tab:app_inmodel}
\footnotesize
\setlength{\tabcolsep}{5pt}
\renewcommand{\arraystretch}{1.12}
\begin{tabular*}{\textwidth}{@{\extracolsep{\fill}}llcccc@{}}
\toprule
Batch & Router & 128K & 256K & 512K & 1M\\
\midrule
\multirow{3}{*}{32} & Original & 20.08 / 1.19 & 19.34 / 2.21 & 22.13 / 4.33 & 25.37 / 8.19\\
 & \method{}, $R=1$ & 20.35 / 0.34 & 16.70 / 0.46 & 19.45 / 0.81 & 18.52 / 1.30\\
 & \method{}, $R=8$ & 19.78 / 0.29 & 17.00 / 0.40 & 19.09 / 0.64 & 18.20 / 1.04\\
\midrule
\multirow{3}{*}{1} & Original & 9.32 / 1.04 & 9.24 / 1.05 & 9.21 / 1.04 & 9.25 / 1.05\\
 & \method{}, $R=1$ & 8.53 / 0.31 & 8.51 / 0.33 & 8.44 / 0.37 & 8.52 / 0.44\\
 & \method{}, $R=8$ & 8.45 / 0.30 & 8.49 / 0.32 & 8.46 / 0.36 & 8.51 / 0.43\\
\bottomrule
\end{tabular*}
\end{table}

\begin{table}[h]
\centering
\caption{Standalone timing of the 10 router layers of Qwen4-35B-A3B as one CUDA graph, in ms, with speedups over the Original in parentheses.}
\label{tab:app_standalone}
\footnotesize
\setlength{\tabcolsep}{5pt}
\renewcommand{\arraystretch}{1.12}
\begin{tabular*}{\textwidth}{@{\extracolsep{\fill}}llcccc@{}}
\toprule
Batch & Router & 128K & 256K & 512K & 1M\\
\midrule
\multirow{3}{*}{32} & Original & 0.588 & 2.126 & 4.256 & 8.126\\
 & \method{}, $R=1$ & 0.241 (2.44\x) & 0.303 (7.02\x) & 0.508 (8.39\x) & 1.183 (6.87\x)\\
 & \method{}, $R=8$ & 0.205 (2.86\x) & 0.250 (8.52\x) & 0.400 (10.63\x) & 0.917 (8.86\x)\\
\midrule
\multirow{3}{*}{1} & Original & 0.194 & 0.242 & 0.259 & 0.371\\
 & \method{}, $R=1$ & 0.164 (1.19\x) & 0.163 (1.48\x) & 0.216 (1.20\x) & 0.283 (1.31\x)\\
 & \method{}, $R=8$ & 0.163 (1.19\x) & 0.163 (1.48\x) & 0.203 (1.28\x) & 0.284 (1.31\x)\\
\bottomrule
\end{tabular*}
\end{table}